\documentclass[a4paper,twoside]{article}

\usepackage{epsfig}
\usepackage{subcaption}
\usepackage{calc}
\usepackage{amssymb}
\usepackage{amstext}
\usepackage{amsmath}
\usepackage{amsthm}
\usepackage{multicol}
\usepackage{pslatex}
\usepackage{apalike}
\usepackage{algorithm2e}
\usepackage[bottom]{footmisc}
\usepackage{graphicx}
\usepackage{booktabs}
\usepackage{tabularx}
\usepackage{comment}
\usepackage{caption}
\usepackage{titlesec}
\usepackage{float}
\usepackage{textcomp}
\usepackage{colortbl}
\usepackage[dvipsnames]{xcolor}
\usepackage{array}
\usepackage{soul}
\usepackage{placeins}
\usepackage{microtype}
\definecolor{lightgray}{gray}{0.85}
\sethlcolor{lightgray}
\newcommand{\cellhl}[1]{\cellcolor{lightgray}#1}
\newcolumntype{Y}{>{\centering\arraybackslash}X}
\usepackage[commandnameprefix=ifneeded,commentmarkup=margin]{changes}

\usepackage{xspace}
\newcommand{\eg}{e.g.\xspace}
\usepackage{url}

\usepackage{SCITEPRESS}     

\begin{document}

\pdfinfo{
  /Title (NLC2: A Lexical and Semantic Predicate Refinement Pipeline for Visual Genome)
  /Author (Giacomo Savazzi, Agnese Chiatti, Alberto Archetti, Eugenio Lomurno, Matteo Matteucci)
  /Keywords (Scene Graph Generation, Visual Genome, Dataset Curation)
}

\title{NLC\textsuperscript{2}: A Lexical and Semantic Predicate Refinement Pipeline \\ for Visual Genome}

\author{\authorname{Giacomo Savazzi\sup{1}\orcidAuthor{0009-0009-1395-2565}, Agnese Chiatti\sup{1}\orcidAuthor{0000-0003-3594-731X}, Alberto Archetti\sup{1}\orcidAuthor{0000-0003-3826-4645}, Eugenio Lomurno\sup{1}\orcidAuthor{0000-0003-4007-3207} and Matteo Matteucci\sup{1}\orcidAuthor{0000-0002-8306-6739}}
\affiliation{\sup{1}Department of Electronics, Information and Bioengineering, Politecnico di Milano, Milano, Italia}
}


\abstract{Scene Graph Generation (SGG) has become an important task in computer vision, with applications spanning visual understanding, image generation, and robotic action planning. Yet training data remains scarce: dense, accurate scene-graph annotation is costly to produce. The de facto large-scale benchmark for SGG, Visual Genome (VG) and its VG150 split, has well-documented quality issues, including noisy, inconsistent, and incomplete annotations, as well as predicate imbalance and strong long-tail effects. Most recent efforts focus on reducing predicate imbalance. In this paper, we address the often overlooked problem of semantic and lexical ambiguity: many predicates describe the same visual relation but differ in annotator wording, forcing models to distinguish effectively identical classes. We systematically analyze VG's predicate vocabulary and propose \textbf{NLC\textsuperscript{2}}, a refinement pipeline combining \textbf{N}ormalization, \textbf{L}emmatization, semantic \textbf{C}lustering with language-model verification, and \textbf{C}anonicalization. We conduct an ablation study of nine pipeline configurations on each of VG~1.2 and~1.4 (18 dataset variants) and publicly release the selected refined dataset. Our dataset reduces unique predicate forms by approximately $64.7\%$ and malformed predicate forms by approximately $70.9\%$, while retaining roughly $5.5\%$ more relationships than the original VG150 splits. Downstream evaluations highlight the benefits and limitations of predicate refinement.}

\onecolumn \maketitle \normalsize \setcounter{footnote}{0} \vfill

\section{\uppercase{Introduction}}
\label{sec:intro}
Scene Graph Generation (SGG) has emerged as a central task at the intersection of perception and reasoning in computer vision. \textit{Scene graphs} that connect objects through labeled relationships provide a structured representation of image components, bridging low-level visual features and high-level semantic understanding. This structure has proven valuable across a broad range of downstream tasks, such as conditioned image generation~\cite{NEURIPS2023_fa64505e}, including synthetic dataset generation~\cite{10.1007/978-3-032-21480-5_27}, as well as three-dimensional scene synthesis~\cite{liu2025controllable3doutdoorscene}, embodied agent planning~\cite{huang2025escacontextualizingembodiedagents}, and aligning vision and language representations~\cite{singh2023coarsetofinecontrastivelearningimagetextgraph}. Accurate SGG models have therefore become an enabling technology to advance visual understanding across an increasing number of applications.

Despite the key role of scene graphs in visual understanding, annotation quality remains a critical bottleneck. Annotating dense scene graphs manually is expensive, as it requires labelling images with both the object bounding boxes or masks and the relationships between different objects. Consequently, the SGG community has consolidated around a small set of large-scale benchmarks that emerged from broader dataset curation efforts. Visual Genome~\cite{krishna2016visualgenomeconnectinglanguage}, originally developed as a dense image dataset and vision-language knowledge base with millions of object, attribute, region, question-answer, and relationship annotations, has become the dominant benchmark for SGG from bounding-box object detections. 
Nearly all modern models are trained on Visual Genome or its curated subset VG150, which restricts the VG vocabulary to 150 object categories and 50 predicates. Yet, because these annotations were collected through crowdsourcing with limited normalization across annotations, semantically similar relations are often expressed with different predicate labels. These issues result in predicate ambiguity, sparse labeling, and a severely long-tailed distribution with respect to predicate frequency~\cite{zhang2019largescalevisualrelationshipunderstanding}.

Many approaches have been proposed to address predicate imbalance, i.e., the tendency of models to over-predict frequent, generic predicates (\eg, \emph{on}, \emph{has}, \emph{wearing}) at the expense of rarer, more informative ones. Debiasing methods include causal-inference frameworks~\cite{9157682} and hierarchical approaches~\cite{jiang2023hierarchicalrelationshipsnewperspective}. Other efforts focus on data-centric refinements of Visual Genome~\cite{9009080,10350620}. However, these methods primarily target distributional bias, relation relevance, or annotation incompleteness rather than vocabulary-wide predicate ambiguity.

In this paper, we consider this different and largely overlooked source of noise, \textbf{predicate ambiguity},  where different labels express the same visual relation. Visual Genome's predicate vocabulary contains numerous lexical variants that differ in verb tense, morphology, prepositional framing, or near-synonymous wording to describe the same underlying visual relation. For example, $\langle\text{person},\text{\emph{wears}},\text{a T-shirt}\rangle$ and $\langle\text{person},\text{\emph{wearing}},\text{a T-shirt}\rangle$ differ lexically, while $\langle\text{cat},\text{\emph{laying on}},\text{a table}\rangle$ and $\langle\text{cat},\text{\emph{resting on}},\text{a table}\rangle$ use semantic alternatives for identical visual features. Such labels force models to distinguish annotator preferences without a learnable visual difference, wasting capacity and penalizing correct predictions that use a different form. 

The issue has not gone entirely unnoticed. TsCM~\cite{sun2023unbiasedscenegraphgeneration} treat semantic confusion as a causal confounder, while SPAN~\cite{cong2024spanlearningsimilarityscene} address its evaluation implications through retrieval-based metrics that tolerate synonymy. GQA~\cite{hudson2019gqa} addresses semantic ambiguity through automatic filtering, synonym consolidation, and manual curation of relationships relevant to Visual Question Answering, while VrR-VG~\cite{9009080} clusters semantically similar predicates among the 500 most frequent. However, to the best of our knowledge, no prior work systematically combines Natural Language Processing and clustering to address both lexical and semantic predicate ambiguity across the full Visual Genome vocabulary. Our work fills this gap through an automated, task-agnostic refinement pipeline.

To this end, we first present a quantitative analysis to characterize the prevalence and structure of predicate redundancy in Visual Genome. Based on results from this analysis, we propose \textbf{NLC\textsuperscript{2}}, a refinement pipeline that progressively reduces predicate ambiguity in four stages: \emph{\textbf{N}ormalization}, \emph{\textbf{L}emmatization}, semantic \emph{\textbf{C}lustering} via contextual sentence embeddings and \emph{\textbf{C}anonicalization} of predicates to the form of action verb followed by a positional particle (e.g., \emph{sit on}). We compose these modular stages into different data refinement ablations, producing dataset variants where the isolated and combined effects of introducing each stage can be more easily compared and evaluated on the state-of-the-art SGG model, REACT++~\cite{neau2026reactefficientcrossattentionrealtime}.

In summary, our contributions are as follows:
\begin{itemize}
    \item A systematic analysis of lexical and semantic ambiguity in VG, identifying morphological variation, synonyms, and annotation noise.
    \item NLC\textsuperscript{2}, a data-centric refinement methodology instantiated as a configurable pipeline of Normalization, Lemmatization, semantic Clustering, and Canonicalization. An ablation study of nine configurations on each of VG~1.2 and~1.4 (18 dataset variants) assesses the effect of each stage and of their order.
    \item Public release of a refined dataset selected through the ablation study, reducing unique predicate forms by approximately $64.7\%$ and malformed predicates by approximately $70.9\%$, with its derived VG150 subset retaining approximately $5.5\%$ more relationships than the corresponding baseline.\footnote{\url{https://github.com/AIRLab-POLIMI/NLC2}}
    \item Evaluation with REACT++~\cite{neau2026reactefficientcrossattentionrealtime}, demonstrating recall and mean-recall improvements and the trade-offs of vocabulary refinement.
\end{itemize}

\vspace{-18pt}
\section{\uppercase{Related Work}}
We organize the related literature along the two axes that situate our contribution within the Scene Graph Generation landscape.

\subsection{Scene Graph Generation Models}
\label{sec:rel-sgg}

SGG methods differ primarily in how they combine object detection and relation prediction. Two-stage approaches detect objects before classifying their relations, often using contextual reasoning, as in IMP~\cite{xu2017scenegraph} and BGNN~\cite{Li_2021_CVPR}. More recent methods prioritize efficiency: REACT~\cite{neau2025reactrealtimeefficiencyaccuracy} introduces YOLO-based detection and relation proposal pruning, while REACT++~\cite{neau2026reactefficientcrossattentionrealtime} adds cross-attention for relation classification. In contrast, one-stage methods such as RelTR~\cite{10105507} and EGTR~\cite{im2024egtr} predict triplets jointly using transformers. Foundation-model approaches further extend SGG through weak supervision, as in LLM4SGG~\cite{kim2024llm4sgg}, or for open-vocabulary prediction, as in ovSGTR~\cite{chen2024expanding}.

Orthogonal to architecture, methods such as CausalTDE~\cite{9157682} and TsCM~\cite{sun2023unbiasedscenegraphgeneration} address predicate frequency bias and semantic confusion through model-level debiasing. Unlike these approaches, our work targets ambiguity in the underlying predicate vocabulary through model-agnostic dataset refinement.

We adopt REACT++ for evaluation because its two-stage architecture allows us to keep object detection fixed, isolating the effects of predicate refinement on relation prediction. Its state-of-the-art performance, combined with efficient training and inference, further facilitates experimentation.

\subsection{Scene Graph Generation Datasets}
\label{sec:rel-data}
Visual Genome~\cite{krishna2016visualgenomeconnectinglanguage} and its VG150 subset remain the dominant benchmarks for bounding-box SGG. PSG~\cite{10.1007/978-3-031-19812-0_11} provides a panoptic counterpart with 56 manually selected predicates, while GQA~\cite{hudson2019gqa}, often used as a secondary benchmark, defines 330 predicates through filtering, synonym consolidation, and manual curation.
Compared to Visual Genome, both datasets show less predicate ambiguity thanks to their smaller, carefully curated vocabularies. However, this curation targets specific tasks rather than general-purpose bounding-box SGG, and comes at the cost of a substantially restricted predicate vocabulary.

A complementary line of work focuses on refining relationship annotations derived from Visual Genome. VrR-VG~\cite{9009080} consolidates semantically similar predicates among the 500 most frequent but the main focus is removing visually irrelevant relations predictable from non-visual cues; VG150-curated~\cite{10350620} constructs an alternative VG150 variant by selecting object and predicate classes to maximize graph connectivity rather than relying solely on frequency, while filtering uninformative part-whole relations. The model-agnostic IETrans~\cite{zhang2022fine} refines ambiguous predicates and recovers missing annotations; and SRD~\cite{10944182} infers missing relations using statistical priors and semantic similarities.

Another direction focuses on scaling annotation through generative models rather than human labeling. LAION-SG~\cite{li2024laion} and SVG~\cite{park2025synthetic} automatically generate scene-graph annotations using Large Language Models (LLMs) and Vision Language Models (VLMs). However, our analysis (Appendix Table~\ref{tab:laion_svg_metrics}) shows that predicate ambiguity also persists in these datasets.

In contrast to approaches that restrict predicate vocabularies or consolidate only frequent labels, our work proposes a systematic framework for lexical and semantic predicate consolidation using natural language processing and clustering. The approach is designed to scale to the full Visual Genome relationship vocabulary and generalize to other densely annotated datasets. We focus on Visual Genome, where the problem is more pronounced and which remains the predominant SGG benchmark, but the approach can be extended to other datasets.

\vspace{-18pt}
\section{\uppercase{Visual Genome Analysis}}
\label{sec:VGAnalysis}
In this section, we analyze predicate annotations from Visual Genome versions~1.2 and~1.4 to identify the main sources of predicate ambiguity and motivate our refinement pipeline (Section~\ref{sec:pipeline}). We distinguish \emph{predicate ambiguity} from \emph{annotation mistakes}, where predicate labels contain malformed or non-predicate content.

\subsection{Dataset Statistics}
\begin{table}[]
    \centering
        \caption{VG predicate annotation statistics for versions 1.2 and 1.4.}
    \footnotesize
    \setlength{\tabcolsep}{8pt}
    \begin{tabular}{@{}lc@{}}
        \toprule
        \textbf{Visual Genome} & \textbf{1.2} \& \textbf{1.4}  \\
         \midrule
         Total Images & 108,077 \\
         Total Relationships & 2,316,104 \\
         Unique Predicates & 33,122 \\
         Predicates occurring $<$ 10 times	& 30,425 (91.8\%) \\
         \bottomrule
    \end{tabular}
    \label{tab:VG_statistics}
\end{table}

Visual Genome contains $33{,}122$ unique predicates, $91.8\%$ of which occur fewer than ten times (Table~\ref{tab:VG_statistics}). The key question is whether these $33{,}122$ predicates truly represent distinct visual relations. If they did, Visual Genome would constitute an exceptionally rich source of relational diversity.
The evidence presented in the following subsections suggests otherwise: a much smaller set of underlying relations is expressed through a large number of surface forms, and the apparent richness of the vocabulary is largely a consequence of this semantic and lexical variation.

\subsection{Predicate Categories}
\begin{figure*}[t]
    \centering
    \includegraphics[width=0.95\linewidth]{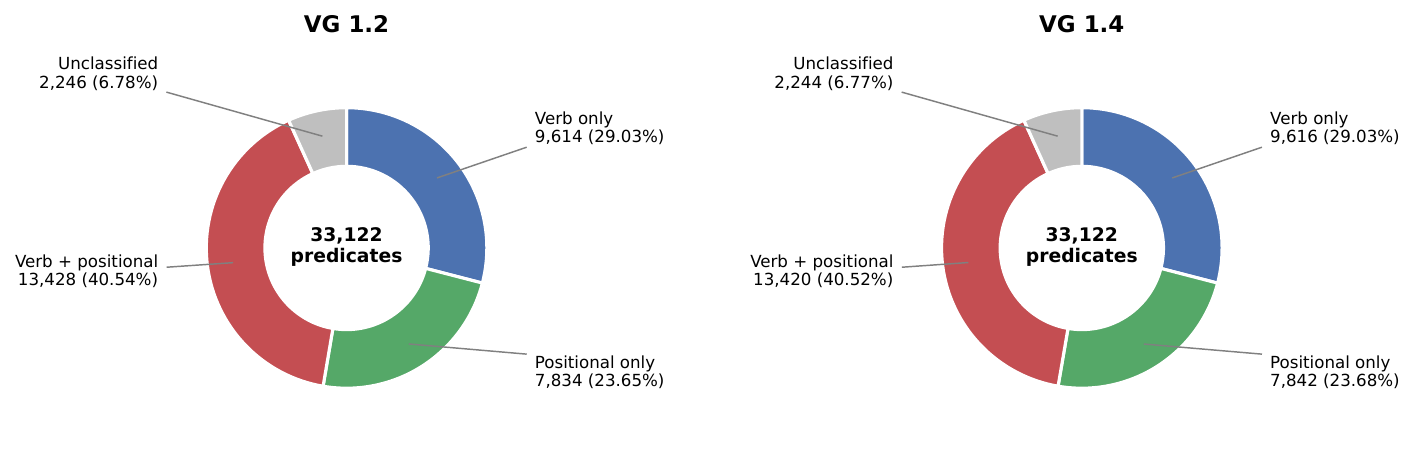}
    \caption{VG predicate composition in versions 1.2/1.4: three structural groups cover $93.22\%/93.23\%$ of $33{,}122$ predicates; $6.78\%/6.77\%$ remain unclassified.}
    \label{fig:VG_predicate_type}
\end{figure*}

Grammatical decomposition (Fig.~\ref{fig:VG_predicate_type}) identifies three main predicate categories: bare verbs ($29.03\%$, e.g., \emph{wearing}), positional expressions ($23.65\%$, e.g., \emph{in front of}), and verb--positional combinations ($40.54\%$, e.g., \emph{sitting on}). The remaining $6.78\%$ are unclassified.
\subsection{Annotation Mistakes}
\begin{table}[t]
    \centering
    \footnotesize
    \caption{VG annotation with mistakes in versions 1.2 and 1.4.}
    \begin{tabular}{@{}lc@{}}
        \toprule
        \textbf{Mistake type} & \textbf{1.2} \& \textbf{1.4}  \\
         \midrule
         Malformed predicates  & 20,140 / 20,147   \\
         \hspace*{1em} with entity (noun) & 13,808 / 13,821  \\
         \hspace*{1em} with attribute (adj.) & 5,691 / 5,678  \\
         \hspace*{1em} Full sentences \& errors & 7,131 / 7,136 \\
         \bottomrule
    \end{tabular}
    \label{tab:VG_noise}
\end{table}
Overall, $60.81\%$ of the $33{,}122$ predicate labels contain mistakes (Table~\ref{tab:VG_noise}), including non-predicate such as  nouns (\emph{tv on desk}) and  attributes (\emph{has black}), as well as conjoined relations (\emph{walking and pushing}), and spelling errors (\emph{agsinst}, \emph{abbove}). Although distinct from predicate ambiguity, these categories often affect labels describing valid visual relationships and must therefore be addressed alongside ambiguity to preserve meaningful annotations and avoid introducing confusion during model training.

\subsection{Verb Ambiguity}
We identify $6{,}441$ distinct verb forms in VG~1.2 and $6{,}438$ in VG~1.4. Of these, 477 are passive forms, which we treat separately because they cannot be reduced to a root form without altering the meaning of the predicate. Forms such as \emph{wear}, \emph{wears}, \emph{wearing}, and \emph{wore} describe the same underlying action but differ in tense or aspect. Such variation largely reflects annotator preferences rather than distinct visual relations. Two-fifths of lemmas occur in multiple forms, and each of the 25 most frequent lemmas has at least four variants.
Turning all conjugations to their lemma reduces verb forms to $4{,}051$ and $4{,}056$ unique verbs, respectively in version 1.2 and 1.4, eliminating approximately $37\%$ of inflectional variation. 

\subsection{Positional Ambiguity}
Positional expressions are another source of lexical ambiguity. Among $21{,}262$ predicates containing positional information, we identify 921 distinct particles or phrases. Many overlap visually: \emph{on}, \emph{on top of}, \emph{atop}, and \emph{upon}; or \emph{near}, \emph{close to}, \emph{nearby}, \emph{by}, \emph{about}, and \emph{close}. Through manual inspection, we identified 26 groups merging up to 232 equivalent positional parts.

\subsection{Semantic Ambiguity}
Beyond lexical variation, semantically similar predicates can describe visually indistinguishable relations. For example, \emph{laying on} and \emph{resting on}, or \emph{running} and \emph{dashing}, may express the same visual information. Together with verb inflection and positional variation, this redundancy inflates the predicate vocabulary due to variance in annotator wording and in the absence of learnable visual differences.

\subsection{Dataset Versions and Preprocessing}
We consider both Visual Genome releases~1.2 and~1.4 because neither version individually reproduces the canonical VG150 dataset when applying the original filtering procedure~\cite{xu2017scenegraph}. The canonical VG150, distributed as \texttt{VG-SGG.h5}\footnote{\url{https://github.com/danfeiX/scene-graph-TF-release/tree/master/data_tools}} and adopted by Neural Motifs~\cite{Zellers_2018_CVPR}, also involved manual object-annotation refinement, yielding yet another variant from the two available releases, in terms of object annotations and relationship grounding. To make our analyses fully reproducible, we process both releases and independently construct their VG150 baselines, ensuring that each refined dataset is compared against the baseline it originates from.

For the predicate analysis, we followed the standard VG150 preprocessing~\cite{xu2017scenegraph}, normalizing whitespaces and case before applying official VG predicate aliases. We then parsed predicates using spaCy~\cite{spacy}. Specifically, we applied the \texttt{en\_core\_web\_trf} model for grammatical decomposition and for analyzing each of the predicate components.

\vspace{-18pt}
\section{\uppercase{NLC\textsuperscript{2} pipeline}}
\label{sec:pipeline}
\begin{figure*}
    \centering
    \includegraphics[width=\linewidth]{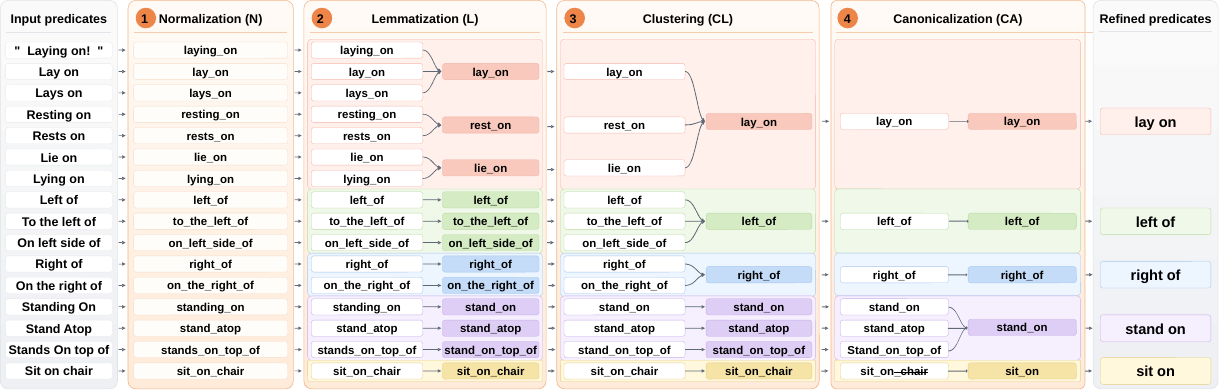}
    \caption{Our four-step refinement pipeline.}
    \label{fig:pipeline}
\end{figure*}
Building on our observation of predicate ambiguity in Visual Genome, we devise a four-step predicate-refinement pipeline (Figure~\ref{fig:pipeline}) that includes Normalization~(\textbf{N}), Lemmatization~(\textbf{L}), Clustering~(\textbf{CL}), and Canonicalization~(\textbf{CA}) operators.  Normalization is the common starting point to all pipeline variants; the other stages can be modularly combined and repeated.

\subsection{Normalization (N)}
The Normalization step extends the preprocessing used to construct VG150~\cite{xu2017scenegraph}. It applies the official VG predicate aliases and standardizes predicate strings through lowercasing, punctuation removal, and whitespace normalization. In addition, it removes special characters, converts spaces and remaining hyphens to underscores, and collapses consecutive underscores. Underscores are then used to split tokens and words in the following steps and are reverted to spaces before saving the dataset.

\subsection{Lemmatization (L)}
The Lemmatization step uses the spaCy~\cite{spacy} \texttt{en\_core\_web\_trf} model to reduce inflectional variation. Each predicate is contextualized using its most frequent \emph{subject--object} pair. When verbal components are not recognized, fallback parsing introduces an auxiliary verb (e.g., is, do) or uses alternative sentence frames (e.g., they \emph{predicate} it, I \emph{predicate} it)  to improve identification. Rule-based corrections also address recurrent lemmatization errors. Active verbs become lemmas, passive forms are preserved, non-passive auxiliaries are removed, and nonverbal components remain unchanged.

\subsection{Clustering (CL)}
For each predicate, we use \emph{all-mpnet-base-v2}\footnote{\url{https://huggingface.co/sentence-transformers/all-mpnet-base-v2}} to encode up to ten of the most frequent subject--predicate--object triples containing that predicate. Within each triple, we mean-pool the contextualized embeddings of the predicate tokens; we then average the resulting vectors across triples and $\ell_2$-normalize the final predicate representation. We apply average-linkage agglomerative clustering with cosine distance and a distance threshold of $0.25$, selected based on the sensitivity analysis reported in Appendix Table~\ref{tab:clustering_threshold_sensitivity}.\\Finally, \emph{Qwen2.5-7B-Instruct} refines the initial clusters by splitting over-merged groups into subclusters of semantically equivalent predicates.

Proximity in the embedding space does not necessarily imply semantic equivalence: for example, \textit{left} and \textit{right} may receive similar representations despite denoting opposite spatial relations. Thus, we refine the initial clusters using \emph{Qwen} to perform pairwise semantic-equivalence judgments between predicates. Namely, for each predicate pair, the prompt provides up to five examples of subject-predicate-object triplets from the dataset and asks the model to determine whether the two predicates express the same visual relationship. These pairwise decisions are then used to partition potentially over-merged clusters into more semantically coherent subclusters.

Within each initial cluster, predicates are processed in descending order of frequency to build subclusters greedily. The first predicate starts a subcluster and serves as its representative. Each subsequent predicate is compared with the representative of each existing subcluster; if judged equivalent, it is also compared with the remaining members. Finally, the predicate is added to the subcluster only if a strict majority of all judgments is positive. 
A predicate that joins no subcluster starts a new one.

\subsection{Canonicalization (CA)}
Canonicalization reduces mistakes and lexical ambiguity by mapping positional particles, including multiword expressions (e.g. ``in front of''), to manually selected canonical forms through predefined substitutions. Each result is contextualized with its most frequent \emph{subject--object} pair and parsed with spaCy \texttt{en\_core\_web\_trf}~\cite{spacy}. Syntactic annotations and rule-based checks retain verbal and positional components in their original order and discard other words. If this procedure would empty the predicate, the post-substitution form is retained.

\vspace{-18pt}
\section{\uppercase{Generated datasets and preliminary observations}}
\label{sec:GeneratedDatasets}
\begin{table*}[t]
\centering
\caption{Summary statistics for the generated datasets version 1.2. The proposed method column is \hl{highlighted}.}
\tiny
\begin{tabularx}{\linewidth}{@{} l *{5}{Y} *{5}{c} @{}}
\toprule
\textbf{Metric} & \textbf{VG} & \textbf{N} & \textbf{N+CL} & \textbf{N+L} & \textbf{N+CA} & \textbf{N+L+CA} & \textbf{N+L+CA+CL} & \textbf{N+L+CL} & \cellhl{\textbf{NLC\textsuperscript{2}}} & \textbf{N+L+CL+CA+CL} \\
\midrule
\multicolumn{11}{@{}l}{\textbf{Dataset size and relationships}} \\
Relationships & 2,316,104 & 2,316,104 & 2,316,104 & 2,316,104 & 2,316,104 & 2,316,104 & 2,316,104 & 2,316,104 & \cellhl{2,316,104} & 2,316,104 \\
Unique Predicates & 33,122 & 32,969 & 29,172 & 29,637 & 17,733 & 12,361 & 11,645 & 27,128 & \cellhl{11,637} & 11,389 \\
\midrule
\multicolumn{11}{@{}l}{\textbf{Predicate frequency and coverage}} \\
Mean Predicate Frequency & 69.926 & 70.251 & 79.395 & 78.149 & 130.610 & 187.372 & 198.893 & 85.377 & \cellhl{199.029} & 203.363 \\
Average Words per Predicate & 2.5116 & 2.5138 & 2.5267 & 2.5865 & 2.0557 & 2.0912 & 2.0897 & 2.5877 & \cellhl{2.0891} & 2.0884 \\
\midrule
\multicolumn{11}{@{}l}{\textbf{Predicate type breakdown}} \\
Number of Verbs & 6,441 & 6,406 & 6,077 & 4,153 & 6,017 & 3,590 & 3,511 & 4,052 & \cellhl{3,476} & 3,452 \\
Number of Positionals & 921 & 921 & 893 & 871 & 483 & 466 & 460 & 856 & \cellhl{462} & 460 \\
Verb Only & 9,614 & 9,594 & 8,376 & 7,870 & 6,049 & 4,841 & 4,591 & 7,189 & \cellhl{4,557} & 4,477 \\
Positional Only & 7,834 & 7,778 & 7,183 & 8,245 & 1,433 & 1,528 & 1,441 & 7,653 & \cellhl{1,460} & 1,429 \\
Verb + Positional & 13,428 & 13,361 & 11,537 & 11,119 & 8,138 & 3,735 & 3,516 & 10,044 & \cellhl{3,513} & 3,423 \\
Unclassified & 2,246 & 2,236 & 2,076 & 2,403 & 2,113 & 2,257 & 2,097 & 2,242 & \cellhl{2,107} & 2,060 \\
\midrule
\multicolumn{11}{@{}l}{\textbf{Error diagnostics}} \\
Malformed Predicates & 20,140 & 20,099 & 18,106 & 19,848 & 6,080 & 6,257 & 5,835 & 18,222 & \cellhl{5,838} & 5,705 \\
\hspace*{1em} with Noun & 13,808 & 13,774 & 12,528 & 14,077 & 3,427 & 3,821 & 3,552 & 12,989 & \cellhl{3,584} & 3,498 \\
\hspace*{1em} with Attribute & 5,691 & 5,682 & 5,085 & 5,623 & 1,636 & 1,698 & 1,572 & 5,105 & \cellhl{1,573} & 1,536 \\
\hspace*{1em} Full sentences \& errors  & 7,131 & 7,132 & 6,337 & 6,869 & 2,268 & 2,204 & 2,072 & 6,260 & \cellhl{2,050} & 2,013 \\
\hline
\end{tabularx}%
\label{tab:full_vocab_1_2}
\end{table*}

\begin{table*}[t]
\centering
\caption{Summary statistics for the generated datasets version 1.4. The proposed method column is \hl{highlighted}.}
\tiny
\begin{tabularx}{\linewidth}{@{} l *{5}{Y} *{5}{c} @{}}
\toprule
\textbf{Metric} & \textbf{VG} & \textbf{N} & \textbf{N+CL} & \textbf{N+L} & \textbf{N+CA} & \textbf{N+L+CA} & \textbf{N+L+CA+CL} & \textbf{N+L+CL} & \cellhl{\textbf{NLC\textsuperscript{2}}} & \textbf{N+L+CL+CA+CL} \\
\midrule
\multicolumn{11}{@{}l}{\textbf{Dataset size and relationships}} \\
Relationships & 2,316,104 & 2,316,104 & 2,316,104 & 2,316,104 & 2,316,104 & 2,316,104 & 2,316,104 & 2,316,104 & \cellhl{2,316,104} & 2,316,104 \\
Unique Predicates & 33,122 & 32,969 & 29,231 & 29,644 & 17,703 & 12,413 & 11,686 & 27,141 & \cellhl{11,688} & 11,427 \\
\midrule
\multicolumn{11}{@{}l}{\textbf{Predicate frequency and coverage}} \\
Mean Predicate Frequency & 69.926 & 70.251 & 79.235 & 78.131 & 130.831 & 186.587 & 198.195 & 85.336 & \cellhl{198.161} & 202.687 \\
Average Words per Predicate & 2.5116 & 2.5138 & 2.5257 & 2.5861 & 2.0555 & 2.0902 & 2.0899 & 2.5873 & \cellhl{2.0868} & 2.0872 \\
\midrule
\multicolumn{11}{@{}l}{\textbf{Predicate type breakdown}} \\
Number of Verbs & 6,438 & 6,404 & 6,096 & 4,160 & 6,015 & 3,576 & 3,490 & 4,038 & \cellhl{3,460} & 3,432 \\
Number of Positionals & 921 & 921 & 895 & 871 & 483 & 466 & 460 & 854 & \cellhl{462} & 458 \\
Verb Only & 9,616 & 9,593 & 8,418 & 7,874 & 6,039 & 4,855 & 4,590 & 7,202 & \cellhl{4,574} & 4,486 \\
Positional Only & 7,842 & 7,783 & 7,197 & 8,244 & 1,433 & 1,529 & 1,452 & 7,667 & \cellhl{1,465} & 1,425 \\
Verb + Positional & 13,420 & 13,356 & 11,536 & 11,122 & 8,113 & 3,770 & 3,542 & 10,031 & \cellhl{3,540} & 3,450 \\
Unclassified & 2,244 & 2,237 & 2,080 & 2,404 & 2,118 & 2,259 & 2,102 & 2,241 & \cellhl{2,109} & 2,066 \\
\midrule
\multicolumn{11}{@{}l}{\textbf{Error  diagnostics}} \\
Malformed Predicates & 20,147 & 20,103 & 18,138 & 19,842 & 6,081 & 6,272 & 5,848 & 18,243 & \cellhl{5,868} & 5,729 \\
\hspace*{1em} with Noun & 13,821 & 13,791 & 12,553 & 14,083 & 3,440 & 3,845 & 3,595 & 13,002 & \cellhl{3,610} & 3,525 \\
\hspace*{1em} with Attribute & 5,678 & 5,665 & 5,098 & 5,613 & 1,627 & 1,686 & 1,566 & 5,110 & \cellhl{1,569} & 1,529 \\
\hspace*{1em} Full sentences \& errors & 7,136 & 7,134 & 6,355 & 6,874 & 2,270 & 2,217 & 2,068 & 6,271 & \cellhl{2,070} & 2,030 \\
\bottomrule
\end{tabularx}%
\label{tab:full_vocab_1_4}
\end{table*}

In the following ablation study, we refer to our four-step pipeline presented in Section~\ref{sec:pipeline} as \textbf{NLC\textsuperscript{2}}. \\To assess the influence of each component on the overall performance, we also test each step in isolation, as well as different combinations of the four steps. Our ablation study results in 9 variants for each of the original VG~1.2 and 1.4 data splits. 

Tables~\ref{tab:full_vocab_1_2} and~\ref{tab:full_vocab_1_4} report the vocabulary statistics and show the complementary effects of the applied operators.

Lemmatization reduces verb-form variation but has limited impact on unique predicates, as predicates are often a combination of verbs with positional particles or non-predicate parts. Moreover, we can observe that, after lemmatization, the number of predicates containing only positional particles increases, while the number of combined predicates decreases. Upon closer inspection, we could map this effect to a known limitation of the chosen NLP model, which often misclassifies infinitive forms as nouns.

Canonicalization has a significant effect on the number of positional particles, almost halving their occurrence. It also has a substantial effect on malformed predicates, as enforcing a verb followed by positional particle format filters out nouns and attributes incorrectly placed inside the predicates.

Clustering has a smaller apparent effect but complements both the L and CA stages by merging synonymous verbs and positional forms. As such, adding the clustering step directly addresses semantic redundancy in addition to lexical factors. Moreover, this step helps recover predicates that originally contained grammatical errors or non-predicate components.

\begin{table*}[t]
\centering
\caption{Changes to the VG150 top-50 predicate vocabulary. Changed-Form predicates are renamed predicates that can be directly mapped to the original vocabulary. Merged Predicates counts the resulting predicates that combine multiple original predicates, while Baseline Predicates Merged counts the original predicates involved in these merges. New Predicates are those with no corresponding form in the original vocabulary. The proposed method column is \hl{highlighted}.}

\tiny
\begin{tabularx}{\linewidth}{@{} l *{4}{Y} *{5}{c} @{}}
\toprule
\textbf{Metric}  & \textbf{N} & \textbf{N+CL} & \textbf{N+L} & \textbf{N+CA} & \textbf{N+L+CA} & \textbf{N+L+CA+CL} & \textbf{N+L+CL} & \cellhl{\textbf{NLC\textsuperscript{2}}} & \textbf{N+L+CL+CA+CL} \\
\midrule
\multicolumn{10}{@{}l}{\textbf{Visual Genome 1.2}} \\
Predicates different from Baseline  & 0 & 6 & 29 & 5 & 36 & 36 & 29 & \cellhl{36} & 36 \\
Unchanged Predicates  & 50 & 44 & 21 & 45 & 14 & 14 & 21 & \cellhl{14} & 14 \\
Merged Predicates  & 0 & 2 & 1 & 2 & 6 & 6 & 2 & \cellhl{7} & 7 \\
Baseline Predicates Merged  & 0 & 4 & 2 & 4 & 16 & 16 & 4 & \cellhl{18} & 18 \\
Changed-Form Predicates  & 0 & 0 & 27 & 1 & 20 & 20 & 24 & \cellhl{18} & 18 \\
New Predicates  & 0 & 4 & 1 & 2 & 10 & 10 & 3 & \cellhl{11} & 11 \\
\shortstack[l]{Relationship Change vs Baseline} & 94 & 8,054 & 3,867 & 12,149 & 35,314 & 37,447 & 9,478 & \cellhl{37,832} & 38,033 \\
\midrule
\multicolumn{10}{@{}l}{\textbf{Visual Genome 1.4}} \\
Predicates different from Baseline  & 0 & 5 & 29 & 5 & 36 & 36 & 29 & \cellhl{36} & 36 \\
Unchanged Predicates & 50 & 45 & 21 & 45 & 14 & 14 & 21 & \cellhl{14} & 14 \\
Merged Predicates & 0 & 2 & 1 & 2 & 6 & 6 & 2 & \cellhl{7} & 7 \\
Baseline Predicates Merged & 0 & 4 & 2 & 4 & 16 & 16 & 4 & \cellhl{18} & 18 \\
Changed-Form Predicates & 0 & 0 & 27 & 1 & 20 & 20 & 24 & \cellhl{18} & 18 \\
New Predicates & 0 & 3 & 1 & 2 & 10 & 10 & 3 & \cellhl{11} & 11 \\
\shortstack[l]{Relationship Change vs Baseline} & 381 & 7,747 & 3,742 & 11,248 & 30,614 & 32,308 & 8,301 & \cellhl{32,426} & 33,475 \\
\hline
\end{tabularx}%
\label{tab:vg150_predicate_provenance}
\end{table*}

\begin{table*}[t]
\centering
\caption{VG150 relationship coverage and predicate-frequency imbalance. Top-10 coverage is reported as a fraction. Predicate classes are split by frequency into head ($>$10K) and tail ($<$5K). The proposed method column is \hl{highlighted}.}
\tiny
\begin{tabularx}{\linewidth}{@{} l *{5}{Y} *{6}{c} @{}}
\toprule
\textbf{Metric} & \textbf{VG150} & \textbf{N} & \textbf{N+CL} & \textbf{N+L} & \textbf{N+CA} & \textbf{N+L+CA} & \textbf{N+L+CA+CL} & \textbf{N+L+CL} & \cellhl{\textbf{NLC\textsuperscript{2}}} & \textbf{N+L+CL+CA+CL} \\
\midrule
\multicolumn{11}{@{}l}{\textbf{Visual Genome 1.2}} \\
Fully-Filtered Relationships & 661,452 & 661,546 & 669,506 & 665,319 & 673,601 & 696,766 & 698,899 & 670,930 & \cellhl{699,284} & 699,485 \\
\shortstack[l]{Mean Relationships per Image} & 7.289 & 7.290 & 7.361 & 7.327 & 7.393 & 7.608 & 7.627 & 7.376 & \cellhl{7.631} & 7.632 \\
\midrule
\multicolumn{11}{@{}l}{\textit{Long-tail balance}} \\
Top-10 Predicate Coverage & 0.888 & 0.888 & 0.891 & 0.895 & 0.885 & 0.892 & 0.890 & 0.889 & \cellhl{0.889} & 0.888 \\
Zipf Exponent & 2.046 & 2.045 & 2.010 & 2.034 & 2.035 & 1.906 & 1.892 & 2.001 & \cellhl{1.907} & 1.897 \\
Head/Tail Ratio & 15.104 & 15.104 & 13.580 & 14.306 & 15.015 & 14.092 & 13.986 & 13.323 & \cellhl{13.630} & 13.580 \\
\midrule
\multicolumn{11}{@{}l}{\textbf{Visual Genome 1.4}} \\
Fully-Filtered Relationships & 592,416 & 592,797 & 600,163 & 596,158 & 603,664 & 623,030 & 624,724 & 600,717 & \cellhl{624,842} & 625,891 \\
\shortstack[l]{Mean Relationships per Image} & 6.787 & 6.791 & 6.859 & 6.823 & 6.883 & 7.063 & 7.079 & 6.863 & \cellhl{7.080} & 7.089 \\

\midrule
\multicolumn{11}{@{}l}{\textit{Long-tail balance}} \\
Top-10 Predicate Coverage & 0.887 & 0.887 & 0.889 & 0.894 & 0.883 & 0.892 & 0.892 & 0.888 & \cellhl{0.889} & 0.887 \\
Zipf Exponent & 2.093 & 2.090 & 2.057 & 2.081 & 2.076 & 1.955 & 1.932 & 2.051 & \cellhl{1.943} & 1.929 \\
Head/Tail Ratio & 15.105 & 15.104 & 13.615 & 14.318 & 14.962 & 14.444 & 14.310 & 13.374 & \cellhl{13.783} & 13.647 \\
\bottomrule
\end{tabularx}%
\label{tab:vg150_distribution_semantics}
\end{table*}

To evaluate the obtained datasets on the SGG task, we apply the same filtering of the original VG150 split~\cite{xu2017scenegraph,Zellers_2018_CVPR}. That is, we retain only the 150 most frequent objects and the 50 most frequent predicates.

Table~\ref{tab:vg150_predicate_provenance} distinguishes form changes, merges, and new predicates in the top-50 vocabularies. Our pipeline changes up to 36 of 50 predicates in both versions, retaining $37{,}832$ ($5.7\%$) more relationships in VG~1.2 and $32{,}426$ ($5.5\%$) in VG~1.4, after filtering.

Table~\ref{tab:vg150_distribution_semantics} shows that all stages increase the number of retained relationships and slightly increase the average number of relationships per image. This greater annotation density is beneficial when coupled with higher annotation quality, because visual relationships missing a label can mislead SGG model training.

The coverage of the top 10 predicates by frequency increases only slightly after applying the proposed pipeline. However, lower Zipf exponents and Head/Tail Ratios notably indicate a flatter predicate distribution and reduced head-tail imbalance in the resulting datasets. These results suggest that our refinement pipeline directly affects a higher proportion of tail predicates than head predicates, effectively producing more balanced dataset counterparts.

\vspace{-18pt}
\section{\uppercase{Experiments}}
\label{sec:Experiments}
Building on the dataset comparison in Section~\ref{sec:GeneratedDatasets}, which shows reduced predicate ambiguity, we directly assess the utility of our pipeline for Scene Graph Generation.
To this end, we train and evaluate REACT++~\cite{neau2026reactefficientcrossattentionrealtime}, a state-of-the-art SGG model on VG, on each dataset variant and baseline. We consider the two standard SGG sub-tasks. Predicate Classification (PredCls) requires predicting relationships given ground-truth object boxes and labels, isolating relationship recognition. Scene Graph Detection (SGDet) requires detecting objects and predicting their relationships directly from the image, evaluating the model's ability to reconstruct the full graph.

Comparing dataset variants poses a trade-off. Evaluating each variant on its own test set captures the full effect of the pipeline. However, the comparison remains only indicative, since the variants differ in vocabulary composition and size, as well as in the number and distribution of evaluated relationships. Conversely, a direct comparison requires a shared test set, which restricts the evaluation to the predicates common to all variants. We define common predicates as those that are unchanged or directly mappable in both directions across all variants and the baseline.

We therefore evaluate each trained model in two settings: an \emph{independent} setting, where each variant is tested on its own test set, and a \emph{shared} setting, where all variants are tested on the same test set, with common vocabularies of 21 and 22 predicates for VG150~1.2 and~1.4, respectively. To track performance in both settings and compare against the original VG150~1.2 and~1.4 datasets, we report recall (R@$K$), mean recall (mR@$K$), and their harmonic mean, F1, at $K{=}100$.

\begin{table}[t]
    \centering
    \caption{Training configuration.}
    \scriptsize
        \begin{tabularx}{\linewidth}{@{}lclY@{}}
            \toprule
            \textbf{Parameter} & \textbf{Value} &
            \textbf{Parameter} & \textbf{Value} \\
            \midrule
            Base learning rate & $2.0\times10^{-4}$ &
            Batch size & 16 \\
            Minimum learning rate & $5.0\times10^{-7}$ &
            Accumulation steps & 2 \\
            Weight decay & 0.05 &
            Effective batch size & 32 \\
            Epochs & 20 &
            Logit adjustment $\tau$ & 0.5 \\
            Warmup epochs & 2 &
            Seeds & 0--4 \\
            \bottomrule
        \end{tabularx}
    \label{tab:train_config}
\end{table}

\subsection{Implementation Details}
We use the public REACT++ implementation~\cite{neau2026reactefficientcrossattentionrealtime}\footnote{\url{https://github.com/Maelic/SGG-Benchmark}}. Since only predicate annotations change in our configuration, we reuse its frozen, pretrained YOLOv8m~\cite{redmon2016you,yolov8_ultralytics} detector. Table~\ref{tab:train_config} lists our settings. Hyperparameters not included in this list maintain the REACT++ default values. We trained each model for 20 epochs on one NVIDIA RTX~A6000 GPU with five seeds. Results are averaged across seeds. 

\vspace{-18pt}
\section{\uppercase{Results}}
\label{sec:Results}
We evaluate the nine predicate-processing configurations on the VG150 datasets derived from Visual Genome~1.2 and~1.4, using the state-of-the-art model REACT++~\cite{neau2026reactefficientcrossattentionrealtime}.
Figures~\ref{fig:sgg_all_predicates_changes} and~\ref{fig:sgg_common_predicates_changes} report percentage-point (pp) differences from the same-version VG150 baseline, averaged across seeds. Absolute scores appear in Appendix Tables~\ref{tab:appendix_vg150_all_mean_std} and~\ref{tab:appendix_vg150_common_mean_std}.

\subsection{Independent evaluation}
\label{sec:full_vocab}

\begin{figure*}[t]
    \centering
    \includegraphics[width=0.95\textwidth]{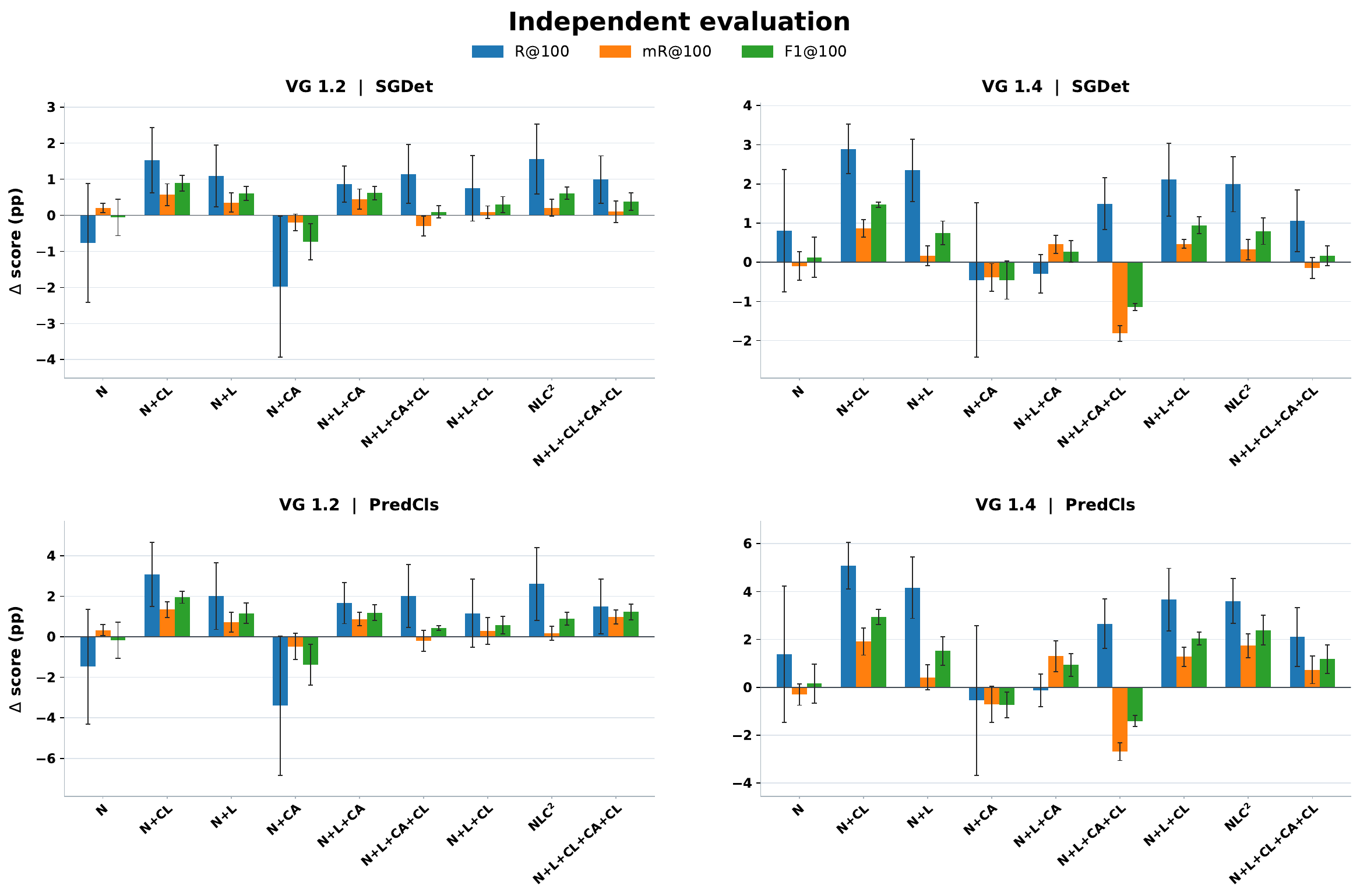}
    \caption{Independent evaluation SGDet and PredCls on VG~1.2/1.4. Bars show mean changes in R@100, mR@100, and F1@100 (pp) from the same-version VG150 baseline, with standard deviations.}
    \label{fig:sgg_all_predicates_changes}
\end{figure*}

Figure~\ref{fig:sgg_all_predicates_changes} reports scores on the SGDet and PredCls tasks on each variant's independent test set. Because predicate vocabularies and test relationships differ, these results describe the respective datasets rather than enabling a direct comparison across datasets so metric gains do not necessarily imply a better dataset.

Most combinations improve performance on both tasks, except for \textbf{N}, \textbf{N+CA}, and \textbf{N+L+CA+CL}. The trends are similar, differing mainly in magnitude, suggesting that the results are robust even to the added complexity of detecting objects before classifying predicates. In particular, the \textbf{N+CL} combination achieves the highest F1@100 on both versions of Visual Genome. On VG~1.2, F1@100 improves by $+0.890$~pp in SGDet and $+1.948$~pp in PredCls, with corresponding gains of $+1.528$ and $+3.076$~pp in recall and $+0.568$ and $+1.342$~pp in mean recall. The improvements are more pronounced on VG~1.4, where F1@100 increases by $+1.472$ and $+2.944$~pp, recall by $+2.894$ and $+5.078$~pp, and mean recall by $+0.866$ and $+1.912$~pp in SGDet and PredCls, respectively. The combination of Normalization and Lemmatization also improves the metrics in both versions and settings, although by smaller margins. By contrast, \textbf{N+CA} degrades all metrics relative to the baseline. An analysis of predicate-level recall scores indicates that this performance degradation is mainly driven by two predicates: \textit{wearing} and \textit{along}. For \textit{wearing}, the effect is related to error reduction increasing the frequency of the equivalent predicate \textit{wears}. The predicate \textit{wears} is among those most affected by errors, and error reduction increases the number of retained annotations labeled \textit{wears}, bringing its frequency closer to that of \textit{wearing}. This causes predictions to be split between the two predicates. In fact, this effect does not occur when Canonicalization follows Lemmatization. The issue with \textit{along} is a limitation of the NLP model caused by its misclassification of verbs, this is discussed in more detail in Section~\ref{sec:Limitations}.

Among configurations applying all four stages once, \textbf{NLC\textsuperscript{2}} performs best overall: F1@100 gains are $+0.614$/$+0.892$~pp in SGDet and PredCls on VG~1.2 and $+0.794$/$+2.390$~pp on VG~1.4. \textbf{N+L+CA+CL} and \textbf{N+L+CL+CA+CL} tend to perform worse. A potential explanation of this result, alongside the Canonicalization limitations already noted above, lies in the Clustering tendency to over-merge predicates, if applied after Canonicalization.

\begin{figure*}[t]
    \centering
    \includegraphics[width=0.95\textwidth]{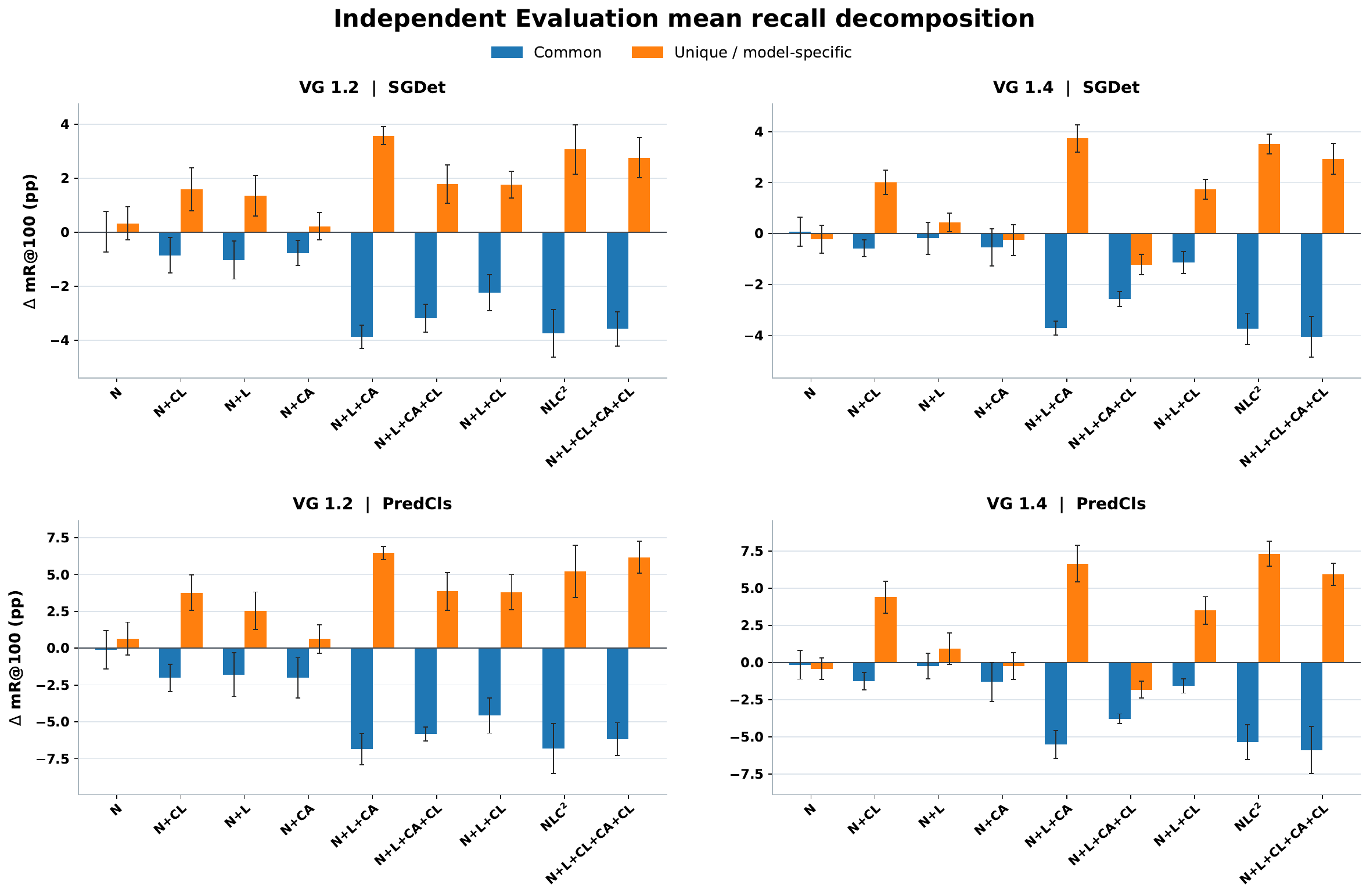}
    \caption{Independent evaluation mR@100 for Common and Unique/model-specific predicates. Bars show mean changes (pp) from the corresponding predicate group of the same-version VG150 baseline under SGDet and PredCls.}
    \label{fig:sgg_full_vocab_split}
\end{figure*}

 For a better analysis, Figure~\ref{fig:sgg_full_vocab_split} decomposes the obtained mean recall into \textbf{Common} predicates shared across configurations and \textbf{Unique} predicates not shared by all models. 

Generally, Unique-predicate recall rises while Common-predicate recall falls. Datasets with greater vocabulary changes tend to show larger recall improvements for the Unique predicates, accompanied by larger decreases for the Common predicates. These changes can nevertheless lead to improvements in overall recall and mean recall. The following shared evaluation provides a clearer picture of performance on the Common predicates, offering a direct comparison, as it ensures the exact same number of relationships for each common predicate during testing.

\subsection{Shared evaluation}
\label{sec:common_vocab}

\begin{figure*}[t]
    \centering
    \includegraphics[width=0.95\textwidth]{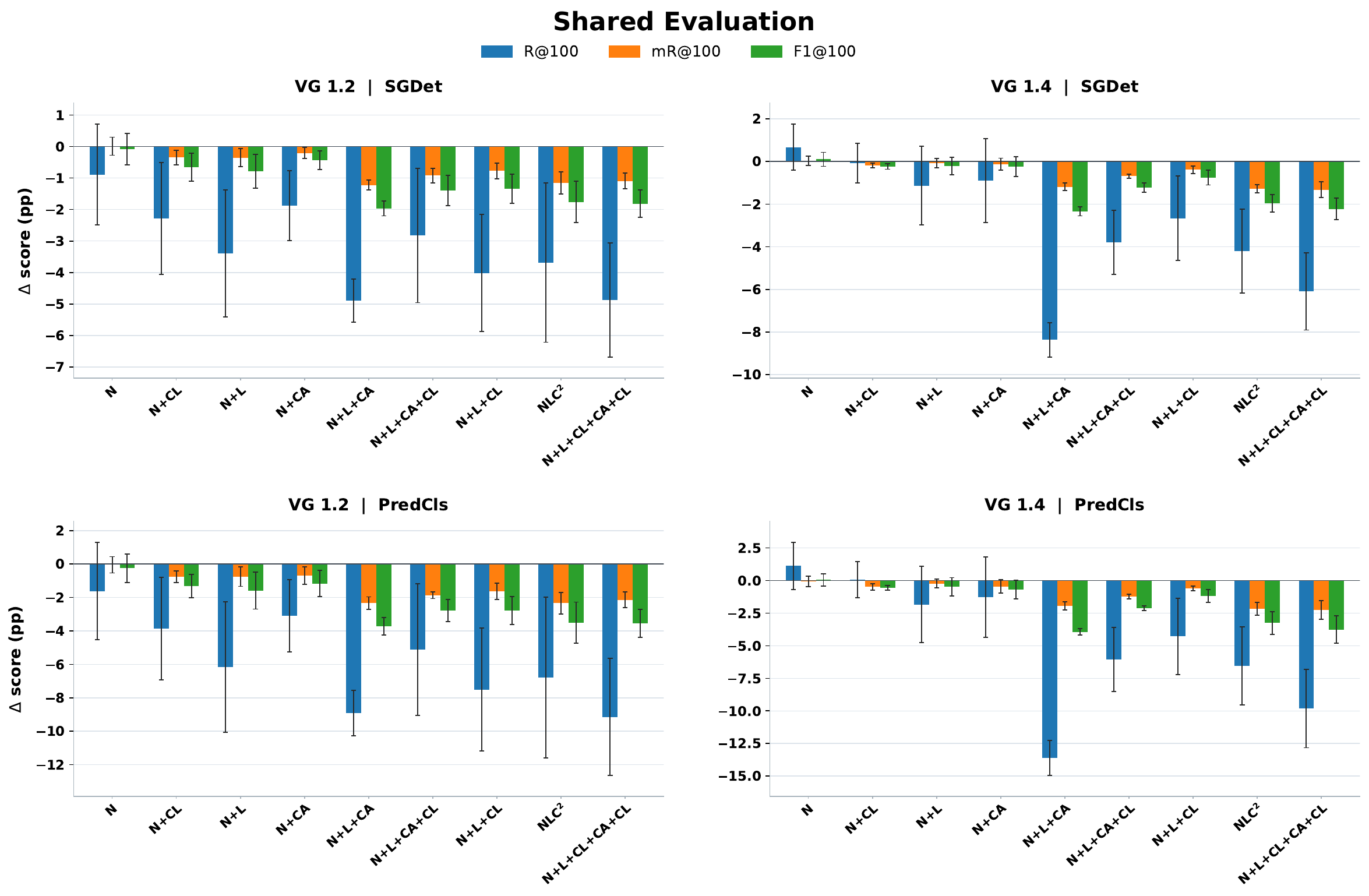}
    \caption{Shared evaluation SGDet and PredCls for VG~1.2/1.4. Bars show mean changes in R@100, mR@100, and F1@100 (pp) from the same-version VG150 baseline, with standard deviations.}
    \label{fig:sgg_common_predicates_changes}
\end{figure*}

We evaluate all variants on a fixed test set from the baseline, avoiding differences in vocabulary composition and test relationships. Figure~\ref{fig:sgg_common_predicates_changes} reports both versions and evaluation modes.

\begin{figure}
    \centering
    \includegraphics[width=0.95\linewidth]{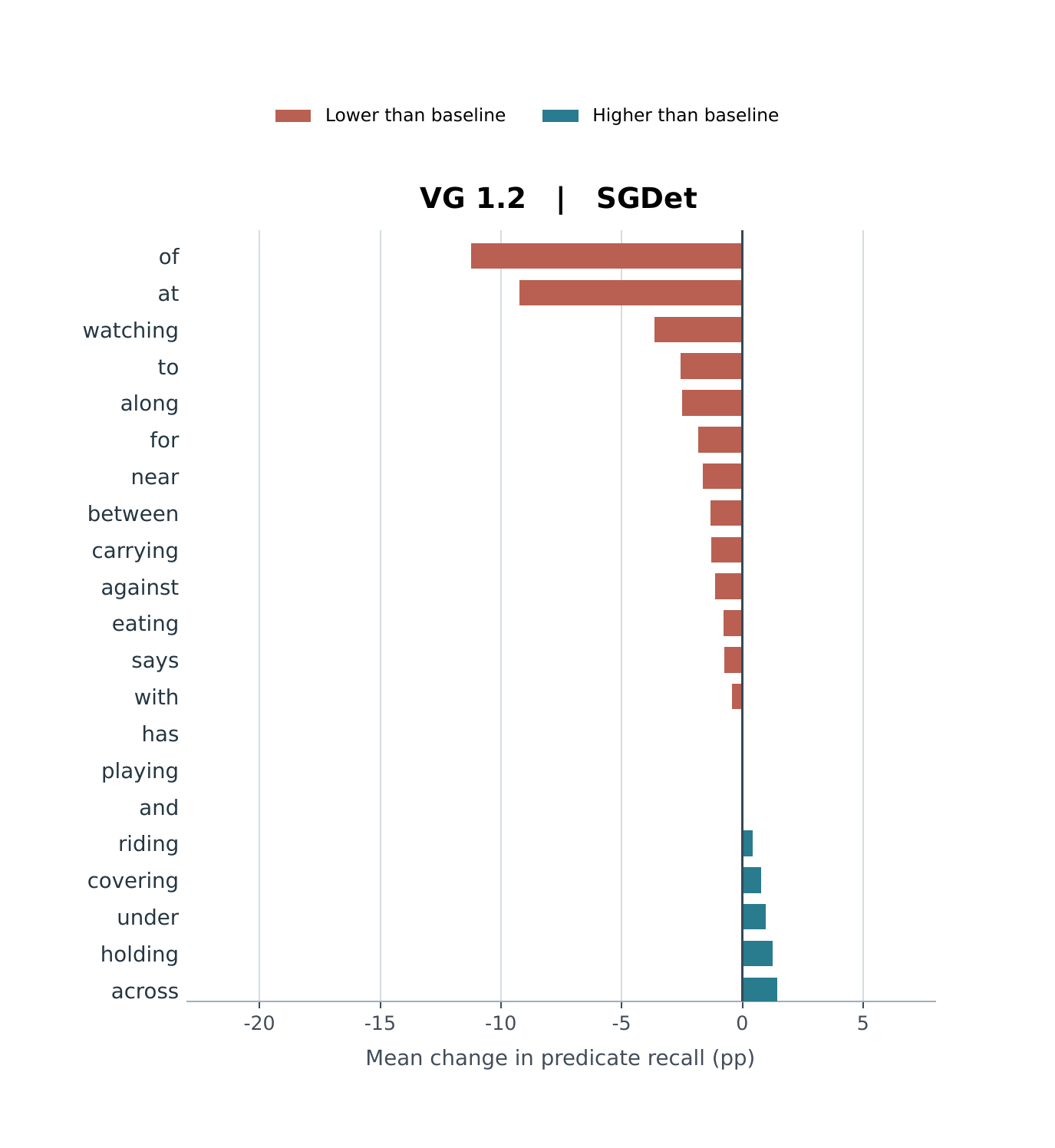}
    \includegraphics[width=0.95\linewidth]{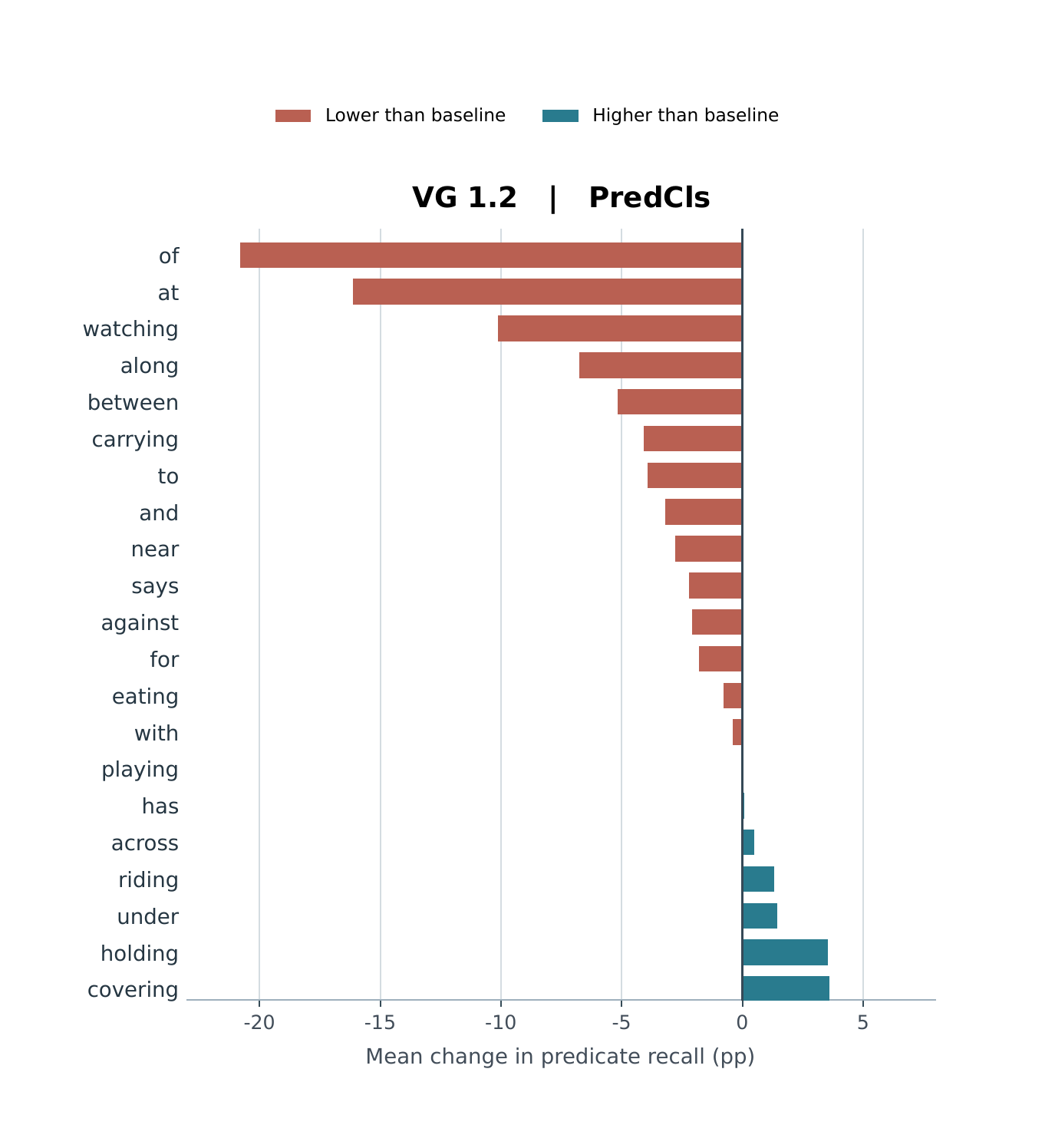}
    \caption{Common-predicate recall changes from baseline, averaged across generated datasets for version 1.2.}
    \label{fig:Common_pred_changes_mean}
\end{figure}

\begin{figure}
    \centering
    \includegraphics[width=0.95\linewidth]{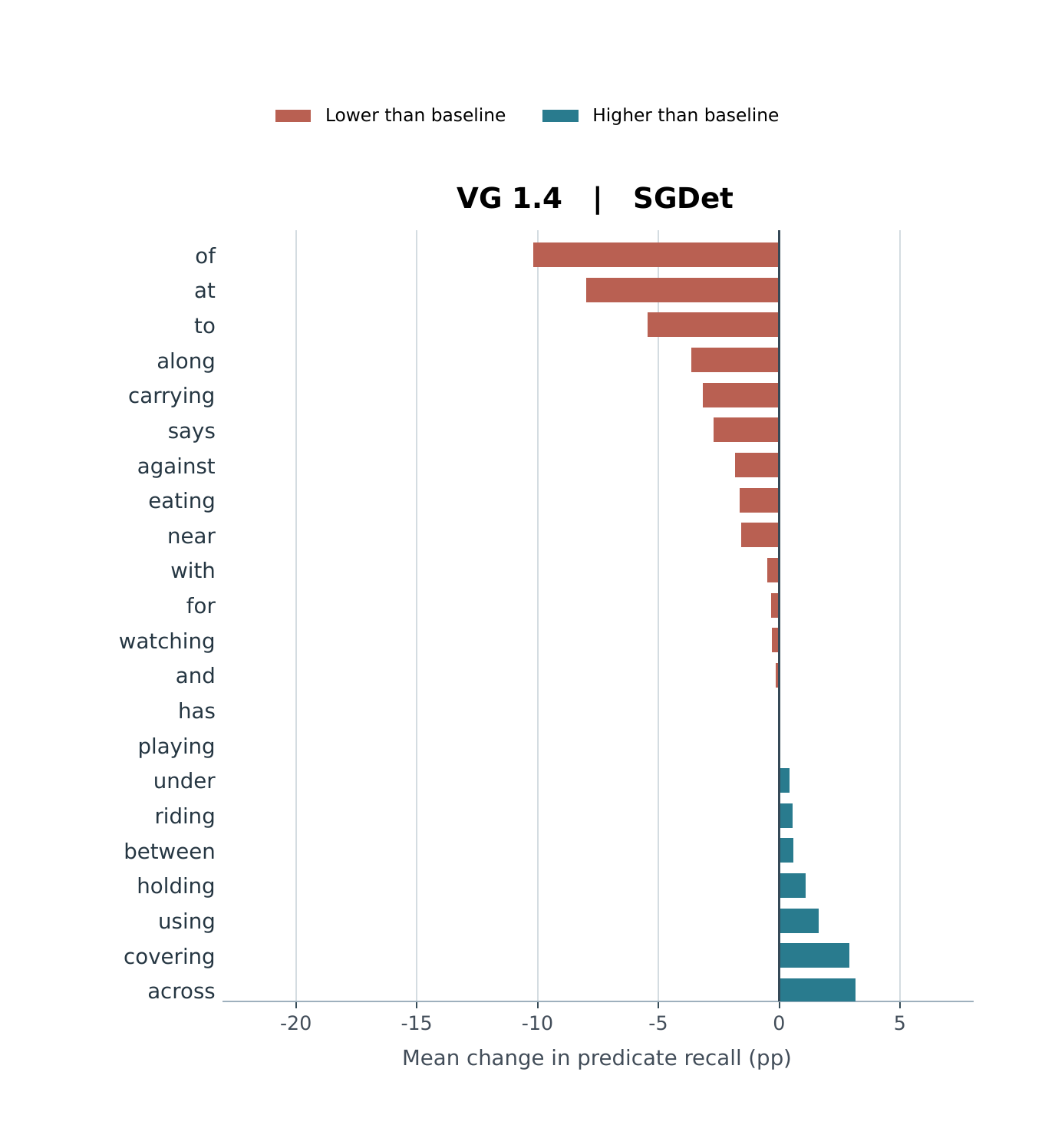}
    \includegraphics[width=0.95\linewidth]{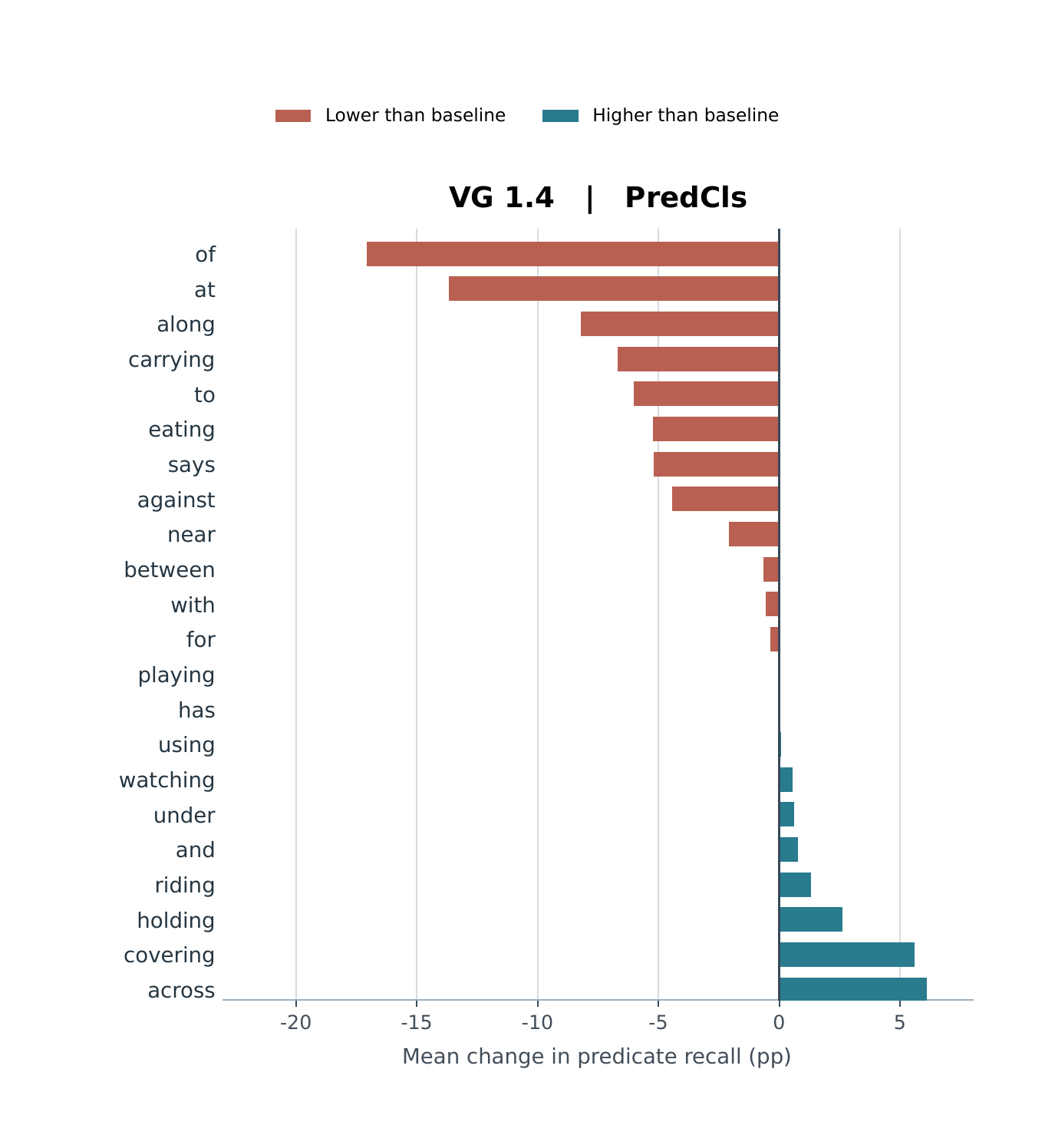}
    \caption{Common-predicate recall changes from baseline, averaged across generated datasets for version 1.4.}
    \label{fig:Common_pred_changes_mean_1_4}
\end{figure}

Since the vocabulary is restricted to common predicates, the trend matches the previous predicate decomposition: more processing and greater vocabulary changes generally worsen common-predicate performance. To investigate this behavior, we analyzed the recall of each common predicate. Figures~\ref{fig:Common_pred_changes_mean} and~\ref{fig:Common_pred_changes_mean_1_4} shows per-predicate recall differences averaged across datasets.

This analysis shows that most of the negative effects across all datasets and evaluation settings are mainly associated with two predicates: \textit{of} and \textit{at}. Both are general head predicates, and two factors contribute to their behavior. The first is a known behavior of SGG models: when the prediction of a more specific predicate improves, the model may favor it over a more general predicate with overlapping meaning. As a result, relationships previously predicted using the general predicate may instead be assigned to the more specific one, reducing the recall of the former. This decrease does not necessarily indicate a negative outcome, as it may reflect the model's improved ability to distinguish more specific relationships. The second factor is a limitation of our pipeline, discussed in Section~\ref{sec:Limitations}.

\vspace{-18pt}
\section{\uppercase{Limitations}}
\label{sec:Limitations}
Three limitations qualify \textbf{NLC\textsuperscript{2}} and its evaluation.

The first limitation concerns the scope of the pipeline and experiments. Our pipeline focuses exclusively on the predicate vocabulary, without addressing the object vocabulary or annotation correctness. VG150 effects are therefore limited to relations involving its object classes. Furthermore, it does not address errors in the original annotations. In particular, it cannot resolve cases where a specific predicate is annotated using a more general one, such as \textit{sit on} or \textit{stand on} being annotated as \textit{on}. Addressing this type of confusion would require re-annotating the dataset.

The second limitation affects predicates such as \textit{of}, \textit{at}, and \textit{along}. This issue arises from the imperfect nature of NLP models. Despite multiple checks and fallback mechanisms, some parts of a predicate can still be incorrectly identified. This mainly affects verbs followed by particles. The presence of these particles can cause the NLP model to incorrectly classify the preceding verbs as nouns, leading to their removal during Canonicalization. As a result, semantically different relationships can be merged into the same predicate, increasing ambiguity rather than reducing it. This issue is particularly significant for \textit{along}, which can express either spatial proximity or, when following an action verb, participation in an action together.

The third limitation concerns the evaluation with SGG models. Time, resource, and model constraints restrict SGG evaluation to VG150's 50 most frequent predicates, although the pipeline processes the full VG vocabulary. The experiments therefore capture only part of its effect and do not assess the remaining, less frequent predicates.

\vspace{-18pt}
\section{\uppercase{Conclusion}}
We identify predicate ambiguity as a substantial and quantifiable problem affecting the reference benchmark for Scene Graph Generation, Visual Genome. In particular, our analyses highlighted key issues related to morphological variants, synonyms, and inconsistent phrasing. To address these issues, we introduce \textbf{NLC\textsuperscript{2}}, a modular refinement pipeline combining Normalization, Lemmatization, semantic Clustering, and Canonicalization. 
Through a systematic ablation study of 18 dataset variants across VG~1.2 and VG~1.4, we characterize the individual and combined contributions of these data refinement stages. Our pipeline reduces unique predicate forms by approximately $64.7\%$ and malformed predicate forms by $70.9\%$, while increasing relationship coverage. We have publicly released the \textbf{NLC\textsuperscript{2}} dataset to support further research on data-centric SGG. 

Our refined dataset improves recall, mean recall, and F1 score in both Scene Graph Detection and Predicate Classification when evaluated with REACT++. These improvements are consistent across most of the nine ablation configurations considered in this study. However, the evaluation restricted to the vocabulary shared between the baseline and the refined datasets reveals an important trade-off: extensive predicate refinement can reduce ambiguity at the expense of performance on existing predicate classes. The ablation study also reveals that processing choices and operator ordering are critical to avoiding parsing errors and excessive predicate merging, which may introduce new confusion rather than reduce it.

While the quality of the original data and annotations limits the potential improvements of our approach, the approach is modular and can be seamlessly applied to other datasets, as demonstrated in our analyses of the LAION-SG~\cite{li2024laion} and SVG-SG~\cite{park2025synthetic} datasets, detailed in Appendix Table~\ref{tab:laion_svg_metrics}. Our analyses show that predicate ambiguity persists even in automatically generated scene-graph datasets. These observations highlight the need for new, higher-quality benchmarks that explicitly account for these problems since the earliest design and data collection phases. As such, findings from this paper can provide a guideline for future SGG contributions.

Beyond Scene Graph Generation, the proposed method could be applied to other domains affected by lexical and semantic ambiguity in relational annotations, such as medical imaging and scientific knowledge extraction. These applications may require domain-specific canonicalization rules and models able to discern specialized jargon and subtle semantic differences. In dynamically growing datasets, the bottom-up, data-driven nature of NLC\textsuperscript{2} allows for adaptations to incrementally compare newly acquired predicates against existing clusters.

Overall, this work highlights predicate ambiguity as an important but often underexplored aspect of dataset quality that should be considered alongside predicate imbalance. Future work will focus on improving parsing robustness and extending the evaluation to other datasets to assess the full impact of predicate refinement for scene understanding.

\vspace{-18pt}
\section*{\uppercase{Generative AI Statement}}
\vspace{-6pt}

Claude (Anthropic) and ChatGPT (OpenAI) were used to review and edit the manuscript; the authors reviewed all outputs and take full responsibility for the content.

\vspace{-18pt}
\section*{\uppercase{Acknowledgements}}
\vspace{-6pt}
G. Savazzi is supported by a PhD scholarship funded by the Italian Ministry of University and Research (MUR). This work has also been partially funded through the MUR SOE ``Young Researchers'' initiative (project ID SOE\_20240000048). 

\FloatBarrier

\bibliographystyle{apalike}
{\small
\bibliography{main}}
\newpage
\onecolumn
\section*{\uppercase{Appendix}}
\label{sec:appendix}
\begin{table}[H]
\centering
\caption{Clustering-threshold sensitivity under independent evaluation. Absolute R@100, mR@100, and F1@100 are mean $\pm$ standard deviation over five seeds, rounded to one decimal; bold marks the highest unrounded means. Selected $\tau=0.25$ maximizes R@100 and F1@100 in both SGDet and PredCls.}
\footnotesize
\begin{tabularx}{\linewidth}{@{}c|YYY|YYY@{}}
\toprule
 & \multicolumn{3}{c|}{\textbf{SGDet}} & \multicolumn{3}{c}{\textbf{PredCls}} \\
\textbf{Threshold $\tau$} & \textbf{R@100} & \textbf{mR@100} & \textbf{F1@100} & \textbf{R@100} & \textbf{mR@100} & \textbf{F1@100} \\
\midrule
0.05 & $33.7\,\pm\,0.3$ & $18.1\,\pm\,0.2$ & $23.5\,\pm\,0.1$ & $59.5\,\pm\,0.5$ & $34.9\,\pm\,0.4$ & $44.0\,\pm\,0.2$ \\
0.10 & $33.9\,\pm\,0.3$ & $18.1\,\pm\,0.3$ & $23.6\,\pm\,0.2$ & $59.8\,\pm\,0.5$ & $34.3\,\pm\,0.3$ & $43.6\,\pm\,0.2$ \\
0.15 & $33.4\,\pm\,0.4$ & $19.0\,\pm\,0.5$ & $24.2\,\pm\,0.3$ & $58.9\,\pm\,0.7$ & $36.1\,\pm\,1.1$ & $44.7\,\pm\,0.6$ \\
0.20 & $33.7\,\pm\,0.3$ & $18.5\,\pm\,0.3$ & $23.9\,\pm\,0.1$ & $59.5\,\pm\,0.6$ & $35.1\,\pm\,0.6$ & $44.2\,\pm\,0.3$ \\
\textbf{0.25} & $\mathbf{33.9}\,\pm\,0.1$ & $18.9\,\pm\,0.1$ & $\mathbf{24.3}\,\pm\,0.1$ & $\mathbf{59.9}\,\pm\,0.2$ & $\mathbf{36.1}\,\pm\,0.2$ & $\mathbf{45.1}\,\pm\,0.2$ \\
0.30 & $33.1\,\pm\,0.1$ & $18.9\,\pm\,0.2$ & $24.1\,\pm\,0.1$ & $58.3\,\pm\,0.3$ & $35.9\,\pm\,0.0$ & $44.5\,\pm\,0.1$ \\
0.35 & $33.0\,\pm\,0.5$ & $\mathbf{19.1}\,\pm\,0.1$ & $24.2\,\pm\,0.2$ & $58.1\,\pm\,1.0$ & $36.1\,\pm\,0.2$ & $44.6\,\pm\,0.4$ \\
\bottomrule
\end{tabularx}%
\label{tab:clustering_threshold_sensitivity}
\end{table}

\begin{table}[H]
\centering
\caption{Independent evaluation SGDet and PredCls on VG~1.2/1.4. Absolute R@100, mR@100, and F1@100 are mean $\pm$ standard deviation over five seeds. The proposed method row is \hl{highlighted}.}
\footnotesize
\begin{tabularx}{\linewidth}{@{}l|YYY|YYY@{}}
\toprule
& \multicolumn{3}{c|}{\textbf{SGDet}} & \multicolumn{3}{c}{\textbf{PredCls}} \\
\textbf{Dataset} & \textbf{R@100} & \textbf{mR@100} & \textbf{F1@100} & \textbf{R@100} & \textbf{mR@100} & \textbf{F1@100} \\
\midrule
\multicolumn{7}{@{}l}{\textbf{Visual Genome 1.2}} \\
VG150 1.2 & $28.4 \pm 2.0$ & $17.1 \pm 0.2$ & $21.4 \pm 0.6$ & $54.2 \pm 3.5$ & $33.1 \pm 0.2$ & $41.1 \pm 1.0$ \\
N & $27.7 \pm 1.6$ & $17.3 \pm 0.1$ & $21.3 \pm 0.5$ & $52.7 \pm 2.8$ & $33.4 \pm 0.3$ & $40.9 \pm 0.9$ \\
N+CL & $30.0 \pm 0.9$ & $17.7 \pm 0.3$ & $22.2 \pm 0.2$ & $57.3 \pm 1.6$ & $34.5 \pm 0.4$ & $43.0 \pm 0.3$ \\
N+L & $29.5 \pm 0.9$ & $17.5 \pm 0.3$ & $22.0 \pm 0.2$ & $56.2 \pm 1.7$ & $33.8 \pm 0.5$ & $42.2 \pm 0.5$ \\
N+CA & $26.5 \pm 2.0$ & $16.9 \pm 0.2$ & $20.6 \pm 0.5$ & $50.8 \pm 3.4$ & $32.6 \pm 0.6$ & $39.7 \pm 1.0$ \\
N+L+CA & $29.3 \pm 0.5$ & $17.6 \pm 0.3$ & $22.0 \pm 0.2$ & $55.8 \pm 1.0$ & $34.0 \pm 0.3$ & $42.3 \pm 0.4$ \\
N+L+CA+CL & $29.6 \pm 0.8$ & $16.8 \pm 0.3$ & $21.5 \pm 0.2$ & $56.2 \pm 1.6$ & $32.9 \pm 0.5$ & $41.5 \pm 0.1$ \\
N+L+CL & $29.2 \pm 0.9$ & $17.2 \pm 0.2$ & $21.7 \pm 0.2$ & $55.3 \pm 1.7$ & $33.4 \pm 0.7$ & $41.6 \pm 0.4$ \\
\cellhl{NLC\textsuperscript{2}} & \cellhl{$30.0 \pm 1.0$} & \cellhl{$17.3 \pm 0.2$} & \cellhl{$22.0 \pm 0.2$} & \cellhl{$56.8 \pm 1.8$} & \cellhl{$33.3 \pm 0.3$} & \cellhl{$42.0 \pm 0.3$} \\
N+L+CL+CA+CL & $29.4 \pm 0.7$ & $17.2 \pm 0.3$ & $21.7 \pm 0.2$ & $55.7 \pm 1.4$ & $34.1 \pm 0.3$ & $42.3 \pm 0.4$ \\
\midrule
\multicolumn{7}{@{}l}{\textbf{Visual Genome 1.4}} \\
VG150 1.4 & $30.7 \pm 1.5$ & $18.0 \pm 0.4$ & $22.7 \pm 0.7$ & $54.1 \pm 2.6$ & $33.9 \pm 0.5$ & $41.6 \pm 1.1$ \\
N & $31.5 \pm 1.6$ & $17.9 \pm 0.4$ & $22.8 \pm 0.5$ & $55.5 \pm 2.9$ & $33.6 \pm 0.4$ & $41.8 \pm 0.8$ \\
N+CL & $33.6 \pm 0.6$ & $18.9 \pm 0.2$ & $24.2 \pm 0.1$ & $59.2 \pm 1.0$ & $35.8 \pm 0.6$ & $44.6 \pm 0.3$ \\
N+L & $33.0 \pm 0.8$ & $18.2 \pm 0.3$ & $23.5 \pm 0.3$ & $58.3 \pm 1.3$ & $34.3 \pm 0.5$ & $43.2 \pm 0.6$ \\
N+CA & $30.2 \pm 2.0$ & $17.7 \pm 0.4$ & $22.3 \pm 0.5$ & $53.6 \pm 3.1$ & $33.2 \pm 0.8$ & $40.9 \pm 0.5$ \\
N+L+CA & $30.4 \pm 0.5$ & $18.5 \pm 0.2$ & $23.0 \pm 0.3$ & $54.0 \pm 0.7$ & $35.2 \pm 0.6$ & $42.6 \pm 0.5$ \\
N+L+CA+CL & $32.2 \pm 0.7$ & $16.2 \pm 0.2$ & $21.6 \pm 0.1$ & $56.8 \pm 1.0$ & $31.2 \pm 0.4$ & $40.2 \pm 0.2$ \\
N+L+CL & $32.8 \pm 0.9$ & $18.5 \pm 0.1$ & $23.6 \pm 0.2$ & $57.8 \pm 1.3$ & $35.1 \pm 0.4$ & $43.7 \pm 0.3$ \\
\cellhl{NLC\textsuperscript{2}} & \cellhl{$32.7 \pm 0.7$} & \cellhl{$18.4 \pm 0.3$} & \cellhl{$23.5 \pm 0.3$} & \cellhl{$57.7 \pm 0.9$} & \cellhl{$35.6 \pm 0.5$} & \cellhl{$44.0 \pm 0.6$} \\
N+L+CL+CA+CL & $31.7 \pm 0.8$ & $17.9 \pm 0.3$ & $22.9 \pm 0.3$ & $56.2 \pm 1.2$ & $34.6 \pm 0.6$ & $42.8 \pm 0.6$ \\
\bottomrule
\end{tabularx}%
\label{tab:appendix_vg150_all_mean_std}
\end{table}

\begin{table}[H]
\centering
\caption{Shared evaluation SGDet and PredCls on VG~1.2/1.4. Absolute R@100, mR@100, and F1@100 are mean $\pm$ standard deviation over five seeds. Mean recall averages over all 50 training predicates, although only 21 and 22 occur in the test sets, explaining the lower values than in Independent evaluation. The proposed method row is \hl{highlighted}.}
\footnotesize
\begin{tabularx}{\linewidth}{@{}l|YYY|YYY@{}}
\toprule
& \multicolumn{3}{c|}{\textbf{SGDet}} & \multicolumn{3}{c}{\textbf{PredCls}} \\
\textbf{Dataset} & \textbf{R@100} & \textbf{mR@100} & \textbf{F1@100} & \textbf{R@100} & \textbf{mR@100} & \textbf{F1@100} \\
\midrule
\multicolumn{7}{@{}l}{\textbf{Visual Genome 1.2}} \\
VG150 1.2 & $29.7 \pm 0.7$ & $8.6 \pm 0.2$ & $13.3 \pm 0.3$ & $54.5 \pm 1.4$ & $16.9 \pm 0.3$ & $25.8 \pm 0.5$ \\
N & $28.8 \pm 1.6$ & $8.6 \pm 0.3$ & $13.2 \pm 0.5$ & $52.9 \pm 2.9$ & $16.9 \pm 0.5$ & $25.6 \pm 0.9$ \\
N+CL & $27.4 \pm 1.8$ & $8.2 \pm 0.2$ & $12.6 \pm 0.4$ & $50.7 \pm 3.1$ & $16.1 \pm 0.3$ & $24.5 \pm 0.7$ \\
N+L & $26.3 \pm 2.0$ & $8.2 \pm 0.3$ & $12.5 \pm 0.5$ & $48.4 \pm 3.9$ & $16.2 \pm 0.6$ & $24.2 \pm 1.1$ \\
N+CA & $27.8 \pm 1.1$ & $8.4 \pm 0.2$ & $12.9 \pm 0.3$ & $51.5 \pm 2.2$ & $16.2 \pm 0.5$ & $24.6 \pm 0.8$ \\
N+L+CA & $24.8 \pm 0.7$ & $7.4 \pm 0.2$ & $11.3 \pm 0.2$ & $45.6 \pm 1.4$ & $14.6 \pm 0.4$ & $22.1 \pm 0.5$ \\
N+L+CA+CL & $26.8 \pm 2.1$ & $7.7 \pm 0.2$ & $11.9 \pm 0.5$ & $49.4 \pm 3.9$ & $15.0 \pm 0.2$ & $23.0 \pm 0.7$ \\
N+L+CL & $25.7 \pm 1.9$ & $7.8 \pm 0.2$ & $12.0 \pm 0.5$ & $47.0 \pm 3.7$ & $15.3 \pm 0.5$ & $23.0 \pm 0.8$ \\
\cellhl{NLC\textsuperscript{2}} & \cellhl{$26.0 \pm 2.5$} & \cellhl{$7.4 \pm 0.4$} & \cellhl{$11.5 \pm 0.7$} & \cellhl{$47.8 \pm 4.8$} & \cellhl{$14.6 \pm 0.6$} & \cellhl{$22.3 \pm 1.2$} \\
N+L+CL+CA+CL & $24.8 \pm 1.8$ & $7.5 \pm 0.3$ & $11.5 \pm 0.4$ & $45.4 \pm 3.5$ & $14.8 \pm 0.5$ & $22.3 \pm 0.8$ \\
\midrule
\multicolumn{7}{@{}l}{\textbf{Visual Genome 1.4}} \\
VG150 1.4 & $32.8 \pm 1.3$ & $9.6 \pm 0.1$ & $14.9 \pm 0.2$ & $56.3 \pm 1.9$ & $17.8 \pm 0.4$ & $27.1 \pm 0.5$ \\
N & $33.4 \pm 1.1$ & $9.6 \pm 0.2$ & $15.0 \pm 0.3$ & $57.4 \pm 1.8$ & $17.8 \pm 0.4$ & $27.1 \pm 0.5$ \\
N+CL & $32.7 \pm 0.9$ & $9.4 \pm 0.1$ & $14.6 \pm 0.1$ & $56.4 \pm 1.4$ & $17.3 \pm 0.2$ & $26.5 \pm 0.2$ \\
N+L & $31.6 \pm 1.8$ & $9.5 \pm 0.2$ & $14.7 \pm 0.4$ & $54.4 \pm 2.9$ & $17.6 \pm 0.3$ & $26.6 \pm 0.7$ \\
N+CA & $31.9 \pm 2.0$ & $9.5 \pm 0.3$ & $14.6 \pm 0.5$ & $55.0 \pm 3.1$ & $17.4 \pm 0.5$ & $26.4 \pm 0.7$ \\
N+L+CA & $24.4 \pm 0.8$ & $8.4 \pm 0.2$ & $12.5 \pm 0.2$ & $42.7 \pm 1.3$ & $15.9 \pm 0.3$ & $23.1 \pm 0.3$ \\
N+L+CA+CL & $29.0 \pm 1.5$ & $8.9 \pm 0.1$ & $13.6 \pm 0.2$ & $50.2 \pm 2.5$ & $16.6 \pm 0.2$ & $25.0 \pm 0.2$ \\
N+L+CL & $30.1 \pm 2.0$ & $9.2 \pm 0.2$ & $14.1 \pm 0.3$ & $52.0 \pm 2.9$ & $17.2 \pm 0.2$ & $25.9 \pm 0.5$ \\
\cellhl{NLC\textsuperscript{2}} & \cellhl{$28.6 \pm 2.0$} & \cellhl{$8.3 \pm 0.2$} & \cellhl{$12.9 \pm 0.4$} & \cellhl{$49.7 \pm 3.0$} & \cellhl{$15.7 \pm 0.5$} & \cellhl{$23.8 \pm 0.9$} \\
N+L+CL+CA+CL & $26.7 \pm 1.8$ & $8.3 \pm 0.4$ & $12.6 \pm 0.5$ & $46.5 \pm 3.0$ & $15.6 \pm 0.7$ & $23.3 \pm 1.0$ \\
\bottomrule
\end{tabularx}
\label{tab:appendix_vg150_common_mean_std}
\end{table}

\begin{table}[H]
\centering
\caption{Predicate vocabulary statistics for LAION-SG and the publicly released SVG-SG annotations (Stage~2), following the Visual Genome lexical analysis.}
\label{tab:laion_svg_metrics}
\scriptsize
\setlength{\tabcolsep}{3pt}
\renewcommand{\arraystretch}{1.12}
\begin{tabularx}{\linewidth}{@{}>{\raggedright\arraybackslash}X rr @{\hspace{0.9em}}>{\raggedright\arraybackslash}X rr@{}}
\toprule
\textbf{Metric} & \textbf{LAION-SG} & \textbf{SVG-SG} &
\textbf{Metric} & \textbf{LAION-SG} & \textbf{SVG-SG} \\
\midrule
\multicolumn{6}{@{}l}{\textbf{Dataset size and predicate frequency}} \\
Total Images & 542,005 & 93,305 & Relationships & 2,394,538 & 3,949,990 \\
Unique Predicates & 18,732 & 18,981 & Predicates occurring $<10$ times & 14,196 (75.78\%) & 15,875 (83.64\%) \\
Mean Predicate Frequency & 127.831 & 208.102 & Average Words per Predicate & 2.6235 & 3.2241 \\
\midrule
\multicolumn{6}{@{}l}{\textbf{Verb and positional vocabulary}} \\
Number of Verbs & 3,760 & 4,399 & Unique Verb Lemmas & 2,175 & 2,479 \\
Reduction through Lemmatization & 42.15\% & 43.65\% & Passive Verb Forms & 103 & 674 \\
Number of Positionals & 367 & 836 & Predicates with Positional Information & 13,770 (73.51\%) & 12,659 (66.69\%) \\
\midrule
\multicolumn{6}{@{}l}{\textbf{Annotation mistakes}} \\
Malformed Predicates & 9,381 (50.08\%) & 11,544 (60.82\%) & with Noun & 7,250 & 7,923 \\
with Attribute & 532 & 1,907 & Full sentences \& errors & 5,147 & 6,528 \\
\bottomrule
\end{tabularx}
\vspace{0.25em}
\end{table}

\end{document}